\documentclass{article}
\usepackage{iclr2027_conference,times}
\usepackage[T1]{fontenc}
\usepackage[utf8]{inputenc}
\usepackage{amsmath,amssymb,graphicx,booktabs,tabularx,microtype}
\usepackage{caption,placeins,float,needspace}
\usepackage{hyperref,url}
\hypersetup{hidelinks,pdftitle={Which Answers Does Option Rotation Fix? Reference-Dependent Gains After Medical VLM Fine-Tuning},pdfauthor={Wang Jingxin}}
\iclrfinalcopy
\title{Which Answers Does Option Rotation Fix?\\Reference-Dependent Gains After Medical\\VLM Fine-Tuning}
\author{Wang Jingxin\\Institute of Neuroscience, CAS\\\texttt{wangjx7777777@gmail.com}}
\newcommand{\ci}[2]{\ensuremath{[#1,\,#2]}}
\begin{document}
\maketitle
\lhead{}
\raggedbottom
\setlength{\bibsep}{3.4pt plus .2pt minus .1pt}
\begin{abstract}
Aggregating answers across option orders can raise a model's test score. Does it also preserve the specific answers acquired during fine-tuning? We trace two successive decisions on 2,000 five-choice MedXpertQA-MM items, first from Qwen2.5-VL-3B to its PMC-VQA adaptation and then from the adapted model's original response to an aggregate over five cyclic orders. The aggregate corrects 174 errors and introduces 128, a gain of 2.30 percentage points (95\% interval 0.60 to 4.00). Yet it recovers only 70 of 242 fine-tuning regressions while losing 106 of 245 newly correct answers. On these 487 items, the aggregate loses 36 correct responses against the original order but gains 32.2 in expectation against a uniformly selected single order. When we reserve the original order for grouping alone, pooling the other four orders still beats their single-order mean by 4.21 points. The corresponding contrast is uncertain on a smaller four-choice medical set. Across all five-choice items, pooling adds 0.99 points over a random single order (95\% interval $-0.18$ to 2.16). These results distinguish the cost of replacing an existing answer from the value of combining multiple orders. We recommend reporting both comparisons alongside item-level gains and losses.
\end{abstract}

\section{Introduction}
Moving a diagnostic option from C to E can leave the clinical question unchanged. A vision-language model (VLM) may change its answer. Evaluating every cyclic order and aggregating the scores for each answer is an established response to this sensitivity \citep{position,zong,ng}. The resulting accuracy difference has two possible sources. The order supplied by the benchmark may have been unusually unfavorable, and combining several responses may improve on what one response typically achieves.

A second ambiguity arises after domain adaptation. An unchanged test score can conceal many corrections and regressions \citep{negative}. In our five-choice evaluation, a base model and its fine-tuned counterpart differ by just three correct answers. They disagree on correctness for 487 questions. A deployment decision to replace the fine-tuned answer with an aggregate therefore raises a specific question. Which of those 487 answers survive?

We follow each question through both changes. We distinguish the value of replacing the supplied order from the value of pooling relative to a single order drawn uniformly from the same cycle. We also check what happens when the order used to identify fine-tuning gains and regressions is withheld from both scoring procedures. Finally, we test whether signals of answer instability distinguish beneficial changes from harmful ones on separate orders of the same questions.

\section{Related work}
\paragraph{Option order and score aggregation.}
\citet{position} identified preferences for answer identifiers and introduced prior correction. \citet{zong} demonstrated permutation sensitivity in language and vision-language models. \citet{ng} used cyclic relabeling, semantic back-mapping and score aggregation in medical VQA. \citet{jev} studied how well rotation and prior correction transfer to visual decisions read directly from the prompt. We use these ideas to compare two single-order references for the same aggregate and follow the questions affected by a prior model update.

\paragraph{Instability and correctness.}
\citet{peze} connected order sensitivity to competition among close candidates. \citet{ok} distinguished changes in chosen content from skew toward particular letters and found that small margins identify unstable answers. In medical VQA, \citet{ma} reported uneven accuracy across correct-answer positions after fine-tuning on PMC-VQA. We move the correct content through every position within each question. In a separate analysis we measure signals on two orders and evaluate the direction of changes on the remaining orders.

\paragraph{Regressions and measurement.}
\citet{negative} studied newly introduced errors after model updates. \citet{read} showed that first-token scores may disagree with generated answers. Our earlier study of the same model family examined image removal and replacement, training objectives, and answer-token measurement \citep{first}. Here the images stay fixed. Our comparison tracks which gains and losses from a model update persist under a second change to the decision rule. We make no inference about visual grounding from these order interventions.

\section{Design}
\subsection{Models, cohorts and evaluation scope}
We compare Qwen2.5-VL-3B-Instruct \citep{qwen} with the language-only low-rank adaptation \citep{lora} trained on PMC-VQA \citep{pmc,first}. We call them Base and Tuned. For paired execution, Base uses the same backbone with all adapters disabled. Tuned uses the previously selected midpoint checkpoint at its full adapter scale. No weights or prompts were optimized on the rotation results.

We use two components of the public \href{https://huggingface.co/datasets/UCSC-VLAA/MedVLThinker-Eval}{MedVLThinker-Eval} release \citep{think}. The first includes all 110 four-option items among 170 questions in its medical MMMU component \citep{mmmu}. The main cohort includes all 2,000 five-option MedXpertQA-MM questions \citep{med}. We report each separately. These public items had been used in earlier evaluations. The analyses concern this rendering of the tasks and do not provide a blind benchmark submission. Correctness always means agreement with the released key.

For each question, we evaluate the original order and each successive one-place cyclic shift, preserving the images, stem and option texts. This produces 880 four-choice and 20,000 five-choice generations across the two models. Each option visits every slot once. This deterministic cycle covers five of 120 possible orders on a five-choice question. Letter, physical slot and neighboring text can change together. We do not rewrite references inside the options. Appendix~\ref{sec:protocol} documents semantic risks and scoring checks.

\subsection{Two references for the same decision}
For item $i$, let $s_{ir}(j)$ be the raw logit of original content $j$ in order $r$ at the step where the model generates its answer letter. We invert each rotation before pooling. The pooled answer is the unique maximizer of $K^{-1}\sum_{r=0}^{K-1}s_{ir}(j)$ for $K$ options. A tie or an unavailable score restores the actual original response. The choice identities correspond to source option indices, without semantic matching. For the same score vectors, averaging log probabilities yields the same ranking because each order contributes a common normalization term to all candidates.

Let $a_{ir}$ denote correctness of the actual Tuned response in order $r$, $e_i$ correctness of its pooled response, and $\bar a_i=K^{-1}\sum_r a_{ir}$. Then
\begin{equation}
\underbrace{e_i-a_{i0}}_{\text{replace original}}
=\underbrace{\bar a_i-a_{i0}}_{\text{change single-order reference}}
+\underbrace{e_i-\bar a_i}_{\text{pool versus random single order}}.
\label{eq:ref}
\end{equation}
The single-order expectation is exact over the cycle. A fractional count denotes expected correct answers. No questions are sampled to estimate it. The final term includes the specified fallback and compares the complete pooled rule with a single generation.

\subsection{Tracking two changes per question}
Let $b_{ir}$ denote Base correctness. Original-order pairs $(b_{i0},a_{i0})$ define four disjoint groups. A regression is $(1,0)$ and a newly correct answer is $(0,1)$. Recovery and retention are the proportions with $e_i=1$ in these respective groups. Both models can be wrong while choosing different options. We distinguish agreement on correctness from agreement on content throughout.

The five-choice protocol fixed before generation specified comparison with the original order, transition counts and a check restricted to unique original raw maxima for each model. A stable gain across models required both unique-maximum intervals to lie above zero and the gains to remain positive after removing flagged items. The random-order decomposition, cross-order analyses and explanatory subgroups are exploratory. We assign equal weight to questions. We join questions sharing any byte-identical image transitively and resample the resulting 1,965 five-choice or 107 four-choice groups with replacement, retaining all model and order pairs. Intervals are the 2.5th and 97.5th percentiles of 10,000 paired cluster bootstrap replicates with a fixed seed \citep{cluster}. They describe variation over cases conditional on these models and orders, without adjustment for multiple comparisons.

\section{Results}
\subsection{A higher score with losses on the questions changed by fine-tuning}
\begin{table}[H]
\caption{Agreement with the public answer key. The single-order mean is an expected count. Fixes and losses compare the pooled decision with each model's original generation. Changes are percentage points (pp) within each cohort, with 95\% intervals.}
\label{tab:main}
\centering\small\setlength{\tabcolsep}{3.6pt}
\begin{tabular*}{\linewidth}{@{\extracolsep{\fill}}lrrrrl@{}}
\toprule
Model & Original & Single mean & Pooled & Fixes / losses & Change (pp) \\
\midrule
\multicolumn{6}{@{}l}{\textit{MedXpertQA-MM, five options, 2,000 items}}\\
Base &415&417.2&415&108 / 108& $0.00$ \ci{-1.41}{1.45}\\
Tuned &418&444.2&464&174 / 128& $+2.30$ \ci{0.60}{4.00}\\
\midrule
\multicolumn{6}{@{}l}{\textit{MMMU medical subset, four options, 110 items}}\\
Base &54&53.75&60&9 / 3& $+5.45$ \ci{-0.89}{11.61}\\
Tuned &43&45.50&50&14 / 7& $+6.36$ \ci{-1.85}{14.96}\\
\bottomrule
\end{tabular*}
\end{table}

On the five-choice set, Tuned rose from 20.90\% to 23.20\%, while Base remained at 20.75\% (Table~\ref{tab:main}). The paired difference in gains was $+2.30$ pp \ci{0.15}{4.42}. Both scores are near the 20\% expectation of uniform guessing. Restriction to unique original maxima yielded $+2.32$ pp \ci{0.65}{4.00} for Tuned and $-0.16$ pp \ci{-1.56}{1.24} for Base. The prespecified criterion for a stable gain across both models failed.

\begin{figure}[H]
\centering\includegraphics[width=\linewidth]{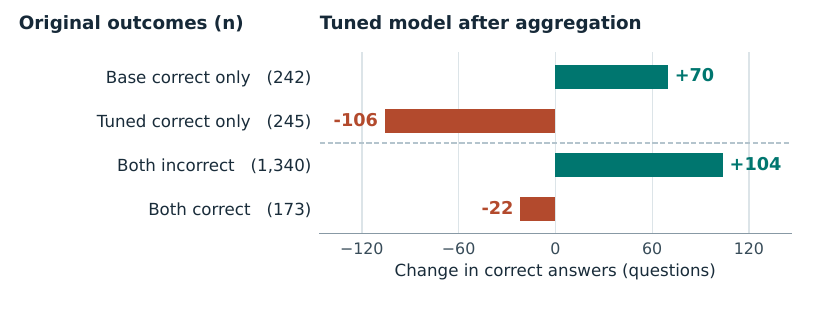}
\caption{Where the 46 additional correct answers came from. Each row fixes the original outcomes of both models. Green bars count corrected Tuned responses and orange bars count previously correct Tuned responses lost after pooling. The first two groups jointly lose 36 correct answers. The remaining two gain 82.}
\label{fig:flow}
\end{figure}

The aggregate changed 742 Tuned answers. Of these, 440 moved from one incorrect option to another. The remaining changes determine the score (Figure~\ref{fig:flow}). Pooling recovered 70 of 242 regressions (28.93\%) and preserved 139 of 245 newly correct answers (56.73\%). The net change among the 487 items was $-7.39$ pp \ci{-12.73}{-2.05}. Corrections of shared errors accounted for 104 of 174 fixes. The large number partly reflects the size of that group, with just 104 of 1,340 shared errors corrected (7.76\%).

Four-choice results qualify this pattern. Among the 35 questions with differing original correctness, pooling recovered 8 of 23 regressions and lost 5 of 12 new successes, a net gain of three. The difference between the two models' gains on all 110 questions was $+0.91$ pp \ci{-8.33}{10.09}. This cohort provides little precision for either direction.

\subsection{A change of reference reverses the result on the same 487 items}
The five single orders yielded 418, 450, 446, 453 and 454 correct Tuned answers. Relative to the original, choosing one order uniformly gained 26.2 expected answers, or $+1.31$ pp \ci{0.00}{2.63}. Pooling contributed a further 19.8, or $+0.99$ pp \ci{-0.18}{2.16}. For Base the two components were $+0.11$ and $-0.11$ pp. The between-model difference in the incremental pooling effect was $+1.10$ pp \ci{-0.27}{2.50}. The original order was the weakest of the five for Tuned. Its replacement overstates the evidence for a general advantage of pooling over one randomly ordered presentation.

\begin{figure}[H]
\centering\includegraphics[width=\linewidth]{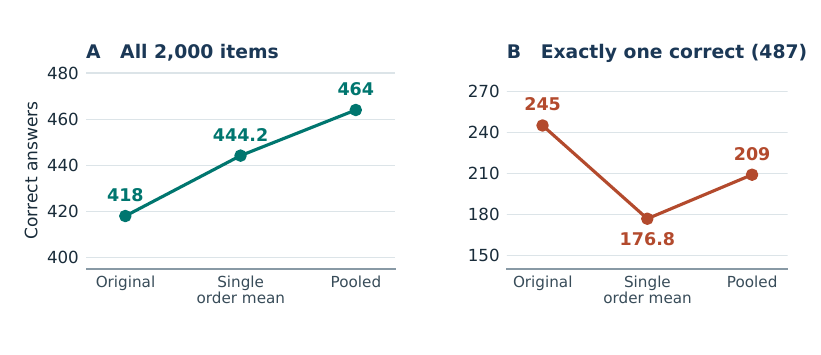}
\caption{Same decision, different reference. The middle point averages correctness across five single generations. The right point scores one decision per question after pooling logits. Panel B fixes the original subset where exactly one model was correct. The panels use different count scales. Connecting lines show contrasts between rules, with no training between points.}
\label{fig:reference}
\end{figure}

On the 487 items where exactly one model was originally correct, switching from the original to a random single order costs 68.2 expected correct responses. Pooling recovers 32.2 of these, or $+6.61$ pp \ci{3.50}{9.83}, leaving the 36-answer deficit (Figure~\ref{fig:reference}). Among shared original errors, the opposite pattern appears. Pooling recovers 104 relative to the original yet falls 36 below the single-order mean (Table~\ref{tab:ref}). An item selected because the original response was wrong can only gain or stay wrong against that response. A newly correct item can only stay correct or lose. These restrictions disappear when the comparator changes.

\begin{table}[H]
\caption{Tuned correct counts by fixed original outcomes. The last column compares pooling with a uniform single order within each group. Rows sum to 2,000 items.}
\label{tab:ref}
\centering\small\setlength{\tabcolsep}{2pt}
\begin{tabular*}{\linewidth}{@{\extracolsep{\fill}}lrrrrl@{}}
\toprule
Original outcome & Items & Original & Single mean & Pooled & Change (pp)\\
\midrule
Base only correct &242&0&56.4&70&$+5.62$ \ci{1.22}{10.08}\\
Tuned only correct &245&245&120.4&139&$+7.59$ \ci{3.05}{12.15}\\
Both incorrect &1,340&0&140.0&104&$-2.69$ \ci{-3.78}{-1.56}\\
Both correct &173&173&127.4&151&$+13.64$ \ci{9.32}{17.96}\\
\bottomrule
\end{tabular*}
\end{table}

\paragraph{Withholding the order used for grouping.}
To remove the direct reuse of the original response for scoring, we formed the same 487-item group with the original order alone. We then pooled only the remaining four orders and compared against their single-order mean. On a pooled tie we assigned the expected accuracy of drawing one of those four orders, so the tie contributed zero increment. The resulting gain was $+4.21$ pp \ci{1.57}{6.91}.

We repeated this calculation with each order serving once as the grouping order. Exactly one model was correct in 2,395 of 10,000 item--order pairs. Across these pairs the gain was $+3.86$ pp \ci{2.15}{5.56}, compared with $-0.49$ pp \ci{-1.25}{0.27} on the other 7,605 pairs and $+0.55$ pp \ci{-0.28}{1.39} overall. There were 488 pooled ties across all pairs. Items entering a group more often contribute more to its estimate. We keep all repeated observations together in resampling. On the four-choice cohort, pooling the remaining three orders yielded $-1.87$ pp \ci{-8.61}{4.73} across the 125 pairs with differing correctness. These are exploratory comparisons on familiar cases with a different endpoint. Membership requires the answer key.

\subsection{Position dependence and candidate competition}
On the original five-choice questions with the key at D or E, Tuned answered 76 of 810 correctly. Averaging over five single orders gave 184.4, almost exactly the 184 after pooling. For the 383 items originally keyed C, the corresponding counts were 167, 90.4 and 106. The largest apparent gains over the original came from D and E, whereas original C items contributed 15.6 of the 19.8 expected additional successes over a random single order.

Every item also places its correct content once at each position. With this common denominator of 2,000 items per position, accuracy at C increased from 12.15\% for Base to 41.85\% for Tuned, while accuracy at D fell from 26.80\% to 11.50\% and at E from 15.70\% to 8.10\%. The four-choice training data never offered E. The larger decline at D cautions against attributing the pattern solely to the missing label. Training frequency, answer wording and position remain associated (Appendix~\ref{sec:protocol}).

\paragraph{Smaller fluctuations, more changes.}
On 1,999 items with complete scores for both models, we centered each order's logits across candidates. The standard deviation of each content's centered score across orders, averaged over contents and items, decreased from 0.393 to 0.316. The mean single-order gap between the highest two logits decreased more sharply, from 0.802 to 0.304. Dividing each item's mean gap by the root mean square of its centered scores yielded 0.840 versus 0.653 on average. The fraction of items with different generated answers across orders rose from 63.93\% to 80.39\% (difference \ci{14.14}{18.76} pp). Even on 665 items with unique raw and processed maxima in every order for both models, the counts rose from 285 to 357.

The answer branch was stable across orders within each model. Across the 9,999 paired usable generations, Base selected a letter at the first generated token and Tuned did so after two prefix tokens. None shared the same candidate token IDs across models. The narrower gaps characterize these natural response formats. They cannot isolate a change in internal medical discrimination.

\paragraph{Which competitor matters?}
For a fixed candidate $x$, we suppress the item index and write
\begin{align}
 A(x)&=\mathop{\mathrm{mean}}_r \big[s_r(x)-\max_{j\ne x}s_r(j)\big],\nonumber\\
 B(x)&=\mathop{\mathrm{mean}}_r s_r(x)-\max_{j\ne x}\mathop{\mathrm{mean}}_r s_r(j).
\end{align}
The gap $B-A$ is nonnegative because every fixed rival scores at most the per-order maximum. A candidate can thus lose on average against each order's best rival yet beat every fixed rival after pooling. Taking $x$ to be the key, no single wrong option tied for or held the strongest wrong score in every order on 1,083 of 1,999 Base items and 1,471 Tuned items. The difference was $+19.41$ pp \ci{16.99}{21.87}. The mean $B-A$ for the key was 0.081 versus 0.105 logits. The corresponding between-model difference in the change of centered key support from the original to the order mean was $+0.009$ \ci{-0.011}{0.029}. Both summaries require the label.

\paragraph{Two cases with only one correct generation each.}
On breast localization item 6221, both original responses were wrong. Tuned favored \emph{Medial} over the keyed \emph{Superior} by 23.125 to 22.625. The pooled scores reversed the choice, 22.50 to 22.70. On acute limb weakness item 6254, Tuned initially favored the keyed \emph{spinal cord infarction} over \emph{transverse myelitis} by 23.0 to 22.5. Pooling reversed the scores to 22.8 and 23.1 and restored the Base error. The parallel score changes had opposite consequences for the test score.

\subsection{Can other orders identify useful changes?}
We measured two signals without labels. The first indicates that the Tuned original response occupied a position with positive average logit offset on other images. The second indicates a smaller relative gap for Tuned than Base after position adjustment. We used two of the four non-original orders to measure the gaps and pooled the other two with the original to evaluate changes. The six possible splits yielded 11,997 evaluable item--split pairs. The three-order decisions agreed with the full five-order ones on 79.33\% of all splits. Appendix~\ref{sec:signals} specifies the calculation.

\begin{figure}[H]
\centering\includegraphics[width=\linewidth]{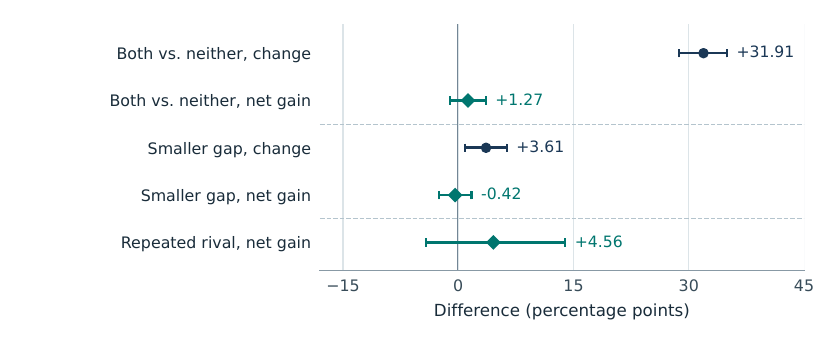}
\caption{Changing an answer and improving correctness. Circles show differences in change rates, diamonds differences in net accuracy gain, with 95\% intervals. The first pair compares both signals present with neither. The second compares a smaller gap with its absence among favorable positions. The last compares repeated versus distinct alternative winners on the subset with identical original answers. Signals and decisions use disjoint sets of orders.}
\label{fig:signals}
\end{figure}

With both signals present, answers changed in 38.72\% of splits versus 6.80\% with neither. The difference in net gain was only $+1.27$ pp \ci{-1.04}{3.57} (Figure~\ref{fig:signals}). A high probability of changing an answer leaves open the direction of the change.

\paragraph{When both models give the same answer.}
On 854 items the original answers matched in content, including 681 shared errors. Tuned pooling corrected 48 responses, damaged 22 and changed one wrong answer to another on 84 items. The remaining 700 answers were unchanged. Net accuracy increased by $3.04$ pp \ci{1.17}{4.96}. The final alternative appeared in at least two of the four non-original generations in 39 of 48 corrections and 18 of 22 losses. The difference was $-0.57$ pp \ci{-19.51}{20.24}. For 28 corrections and 10 losses, the final winner satisfied $A\leq0<B$. This accounting is retrospective because the winner itself was selected by the pooled score.

\clearpage
\subsection{Case studies across five presentations}\label{sec:cases}
We selected four contrasting items from the public export after inspecting outcomes. All orders for an item use the same source images. Correctness refers to agreement with the benchmark key.

\begin{figure}[H]
\centering\includegraphics[width=\linewidth]{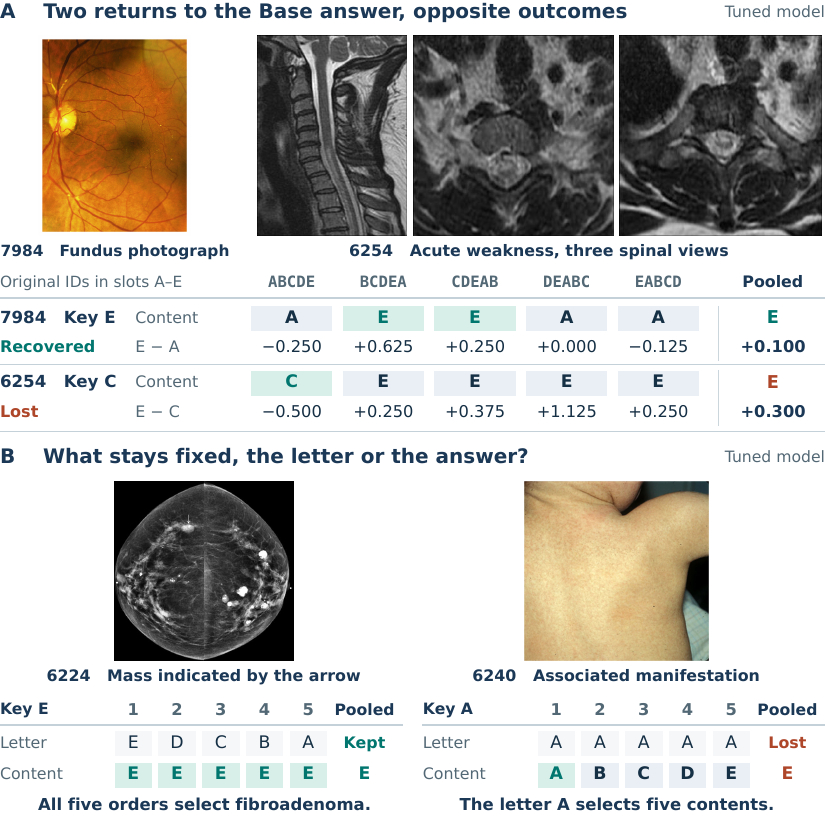}
\caption{Five option orders with fixed images (MedXpertQA-MM via MedVLThinker-Eval \citep{med,think}). Headers list the original contents in slots A through E. Teal marks the keyed answer. Panel A gives the difference between Tuned's logits for Base's original choice (E) and its own original choice (A or C), with the mean at right. Panel B pairs each output letter with the answer it represents.}
\label{fig:cases}
\end{figure}

\noindent\textbf{Two returns to Base.} On the fundus photograph (7984), papilledema (A) won the vote three to two. Pooling recovered the keyed answer, cholesterol emboli (E), by a mean margin of $0.100$ logits over A. On 6254, pooling replaced the keyed spinal cord infarction with transverse myelitis. The pair yielded zero net fixes against the original order and $1-(2/5+1/5)=0.4$ against a random order. Of 334 returns to Base, 70 corrected an error, 62 introduced one and 202 exchanged one error for another.

\smallskip
\noindent\textbf{What stayed constant?} On 6224 every letter selected fibroadenoma. On 6240, five A responses selected five different manifestations. Pooling replaced the keyed granulomatous uveitis with myositis. Appendix~\ref{sec:worked} follows other cases where decision rules disagree.

\clearpage

\begin{table}[H]
\caption{Examples from the shared-answer group. Letters denote original option identities after undoing each rotation. The margins refer to the eventual pooled winner. Each pair shows one correction and one loss. IDs refer to the public evaluation export.}
\centering\small
\begin{tabular*}{\linewidth}{@{\extracolsep{\fill}}rrrrrrl@{}}
\toprule
ID & Key & Five generated choices & Pooled & $A$ & $B$ & Outcome\\
\midrule
6430 & A & E A A A A & A & $+0.225$ & $+0.225$ & Corrected\\
7840 & A & A E E E E & E & $+0.050$ & $+0.150$ & Lost\\
6267 & B & A D E D B & B & $-0.300$ & $+0.125$ & Corrected\\
6240 & A & A B C D E & E & $-0.050$ & $+0.200$ & Lost\\
\bottomrule
\end{tabular*}
\label{tab:case}
\end{table}

Items 6430 and 7840 both show unanimous support for an alternative in the four non-original orders. On 6267 the key won only once. On 6240 the displayed answer was A every time (Figure~\ref{fig:cases}B). These examples illustrate the distinction between repeating a letter, repeating a content and being correct.

\section{Discussion}
An evaluation of option pooling should identify the decision it would replace. For a system currently serving the supplied order, losing 106 of 245 newly correct responses is a real change in keyed outcomes. For a system free to use any one order, the relevant incremental comparison is against a specified distribution over those orders. Both comparisons can be computed on the same items. Reporting only the first conceals how much of the observed difference one could obtain by changing presentation alone.

The item-level comparison also constrains how one might allocate inference. A policy that spends extra computation on unstable items needs an excess of fixes over losses. Our split-order analysis identified large differences in instability with imprecise differences in that excess. Prior correction achieved a similar score to pooling, yet the two rules shared only 95 of the 174 errors fixed by pooling (Appendices~\ref{sec:alternatives} and~\ref{sec:worked}). Similar aggregate scores can support different decisions on individual cases.

\paragraph{Limitations.}
The study follows one backbone, one adapter and one decoding configuration. One cohort is small and the larger cohort is difficult for both models. Question-level intervals condition on these checkpoints. Reusing the same public items for exploratory analyses limits generalization. The grouping contrasts are outcome-conditioned. Holding out an order removes its direct contribution to scoring, while correlations through the same item and cyclic layouts remain. We cannot separate letter tokens, physical positions, neighboring distractors, output format and training exposure. Clinical utility, human reasoning and image reliance require separate evidence. No change to patient care follows from these benchmark results.

\section{Conclusion}
On five-choice medical questions, pooling improved the fine-tuned model's score relative to its original presentation while losing more newly correct answers than it recovered regressions. Relative to a uniform single order, the same 487 questions showed a positive pooling increment. The smaller four-choice comparison was inconclusive. Tracking which answers changed and specifying the single-order reference make these results interpretable together.

\clearpage
\appendix
\section{Protocol and cohort checks}\label{sec:protocol}
\paragraph{Adaptation exposure.}
The original training manifest contained 10,000 PMC-VQA questions. Reconstructing the shuffle up to the selected midpoint gives 5,000 examples from 3,927 image IDs at 625 updates of eight examples each. The reconstruction relies on the training order. Per-item logs were unavailable. The answer-only target placed the letter inside \texttt{<answer>} tags. Low-rank adapters targeted 144 query, key, value and output projections in the language model (rank 16, scale parameter 32, dropout 0.05, 7,372,800 trainable parameters). The vision encoder and merger were frozen. The learning rate was $10^{-4}$. The counts of keyed options A through D were 1,336, 1,472, 1,372 and 820. The most frequent training label was B. In the five-choice evaluation Tuned most often chose C (3,752 of 10,000 presentations). Neither a training frequency effect nor a causal role for the absence of E can be established from these counts.

\paragraph{Generation and inverse mapping.}
For each question we pass the available images in the same sequence followed by the question and parenthesized answer options. The final instruction reads ``Respond with exactly \texttt{<answer>X</answer>}, where X is A, B, C, D, or E.'' For four choices it ends with \emph{A, B, C, or D.} We use greedy generation with at most 16 new tokens, a repetition penalty of 1.05, batch size one, BF16 computation and a processor range of 200,704 to 1,003,520 pixels. We check the input tensors across models and pixels across orders. Parsing accepts a tagged answer, an answer line or a bare label. Only a terminated valid choice counts as correct. For each parsed answer we substitute each possible letter into the partial response and re-encode it. Each must preserve all earlier tokens and differ only at the candidate token. We check the actual token against the processed greedy scores. For order BCDEA, for example, displayed A refers to original content B. We take scores from the original generation without forcing a common prefix.

In the main cohort, Base produced X on the second order of one item (7899). We retain that item in accuracy summaries and omit it only from contrasts requiring complete paired scores. There were 38 Base and 95 Tuned ties in the five-order mean and one Base and five Tuned ties on the four-choice set. Replacing raw by processed pooled scores changed two Base outcomes (415 to 417 correct) and no Tuned choices on the main set.

\paragraph{Semantic risk.}
The pre-generation screen flags lexical references to other options, combinations of letters, embedded labels and relative wording. Some refer to figure panels or ordinary clinical terms. Flagged items stay in the primary cohort. Of 2,000 items, 264 were flagged. Table~\ref{tab:risk} shows how restrictions change the denominators and uncertainty. On the four-choice set, item 6130 contains \emph{both B and C} and item 6184 has an empty D. Excluding eight potentially problematic items in a post hoc check yielded Tuned 40 to 48 and Base 50 to 56 on 102 questions.

\begin{table}[H]
\caption{Five-choice sensitivity checks against the original response. Unique means one highest raw logit in the original order. The last row uses identical items for both models.}
\label{tab:risk}
\centering\small\setlength{\tabcolsep}{3pt}
\begin{tabular*}{\linewidth}{@{\extracolsep{\fill}}lrlrl@{}}
\toprule
& \multicolumn{2}{c}{Base} & \multicolumn{2}{c}{Tuned}\\
\cmidrule(lr){2-3}\cmidrule(lr){4-5}
Restriction & $n$ & Gain (pp) & $n$ & Gain (pp)\\
\midrule
Unique &1,858&$-0.16$ \ci{-1.56}{1.24}&1,679&$+2.32$ \ci{0.65}{4.00}\\
Unflagged &1,736&$-0.23$ \ci{-1.73}{1.27}&1,736&$+1.79$ \ci{0.00}{3.53}\\
Both filters &1,628&$-0.43$ \ci{-1.85}{1.04}&1,468&$+1.84$ \ci{0.07}{3.63}\\
Shared both filters &1,377&$-0.58$ \ci{-2.04}{0.87}&1,377&$+1.74$ \ci{-0.07}{3.56}\\
\bottomrule
\end{tabular*}
\end{table}

\paragraph{Agreement on content versus correctness.}
Base and Tuned originally chose different contents on 1,146 items. Only 487 had different correctness. On the remaining 659, both chose different wrong options. Of 742 Tuned answer changes after pooling, 334 returned to the Base choice (70 fixes, 62 losses), 254 moved to a third choice (56 fixes, 44 losses), and 154 departed from a common original answer (48 fixes, 22 losses). These disjoint groups reconcile the total gain as $8+12+26=46$.

\clearpage
\section{Cross-order diagnostics}\label{sec:signals}
For each model separately, let $z_{irp}$ be the raw logit for position $p$ after subtracting the mean of the five logits in that presentation. We assigned connected image groups to 20 folds. For each target fold, we estimated $b_p$ by averaging $z_{irp}$ at position $p$ over orders and complete items in the preceding fold, wrapping at the first fold. A favorable original position means $b_p>0$ at the original Tuned answer. For two observation orders, subtract $b_p$, align the adjusted scores by content and average over these two orders. Divide the top-two gap in that mean by the root mean square of the ten adjusted scores. Compression means the resulting Tuned ratio is smaller than the Base ratio. We hold the offsets fixed during resampling. Three of 12,000 item--split pairs require the unavailable Base score and are excluded from this signal comparison.

\begin{table}[H]
\caption{Two orders supply signals and the other three decide. Change compares the three-order decision with the original Tuned response. Net gain divides corrections minus losses by the row count. Rows count item--split pairs.}
\centering\small\setlength{\tabcolsep}{3pt}
\begin{tabular*}{\linewidth}{@{\extracolsep{\fill}}llrrrr@{}}
\toprule
Favorable position & Smaller gap & Pairs & Change & Fixes / losses & Net (pp)\\
\midrule
No & No &1,029&6.80\%&15 / 14&$+0.10$\\
No & Yes &939&9.37\%&21 / 13&$+0.85$\\
Yes & No &4,752&35.10\%&398 / 313&$+1.79$\\
Yes & Yes &5,277&38.72\%&451 / 379&$+1.36$\\
\bottomrule
\end{tabular*}
\end{table}

Among the 854 questions with shared original answers, we additionally require both observation orders to have a unique highest-scoring alternative beating that original answer. The two alternatives matched in 389 pairs (54 fixes, 17 losses) and differed in 303 (27 fixes, 12 losses). The difference in net gain was $+4.56$ pp \ci{-4.24}{13.92}. On the shared unflagged unique subset, this contrast was $-4.29$ pp \ci{-13.12}{4.72}. These secondary comparisons do not establish that repeated support identifies safer changes.

\paragraph{Sensitivity to the grouping order.}
Using each order in turn both to define the group where exactly one model was correct and as the single-order reference gives net changes of $-36$, $-46$, $-51$, $-70$ and $-58$ questions within the respective groups. The frozen five-order decision and its original fallback are unchanged. Against the corresponding single orders, whole-cohort changes are $+46$, $+14$, $+18$, $+11$ and $+10$. When the grouping order instead contributes to neither scoring procedure, pooling versus the remaining single-order mean gives $+3.40$ pp \ci{1.39}{5.47} on 1,491 qualifying item--order pairs in the shared unflagged unique subset.

\paragraph{How much score variation follows position?}
Place each centered score in a matrix with content as row and displayed position as column. Every cell is observed once. Let $c_j$ and $u_p$ be the row and column means within that item. Then $z_{jp}=c_j+u_p+\epsilon_{jp}$. The three components are orthogonal by construction. Averaging each component's fraction of the total squared score over the 1,999 complete items gives 69.71\%, 21.42\% and 8.87\% for Base, and 42.36\%, 46.65\% and 10.99\% for Tuned. The positional share grows even as the position component's root mean square decreases from 0.330 to 0.287. The content component falls from 0.769 to 0.294. The residual includes contextual interactions and numerical effects. These are fractions of logit variation, not shares of accuracy or evidence of a specific internal mechanism.

\paragraph{Ranking the key against a rival.}
For each item and order we compare the key separately with all four distractors, awarding 1 for a higher logit, 0.5 for a tie and 0 for a lower logit. Averaged over items, the single-order score was 52.53\% for Base and 52.63\% for Tuned. The paired difference was $+0.11$ pp \ci{-0.86}{1.08} before rounding the two means. Narrow gaps alone provide little information about how often the key outranks a particular rival.

\clearpage
\section{Alternative readouts and inference costs}\label{sec:alternatives}
Table~\ref{tab:rules} separates original-response choices, alignment of continuous scores, and voting. The original alphabetical tie rule changes only original raw ties. The FP32 check recomputes only the final output projection. Plurality voting counts generated contents and retains the original answer on ties. On Tuned, pooling exceeds plurality by $1.30$ pp \ci{0.10}{2.55}. These contrasts use the same public cases.

\begin{table}[H]
\caption{Five-choice correct counts out of 2,000. The last two rows simulate selective completion using archived calls. Prior estimation has its own cost, described below.}
\label{tab:rules}
\centering\small
\begin{tabular*}{\linewidth}{@{\extracolsep{\fill}}lrrr@{}}
\toprule
Decision rule & Base & Tuned & Tuned calls\\
\midrule
Actual original response &415&418&2,000\\
Original with alphabetical tie resolution &415&432&2,000\\
Original final projection in FP32 &412&424&2,000\\
Five-order plurality &407&438&10,000\\
Five-order mean of raw logits &415&464&10,000\\
First two orders pooled &425&436&4,000\\
Continue on content disagreement &414&461&7,225\\
Continue on smaller gaps for half the items &415&464.84&7,000\\
\bottomrule
\end{tabular*}
\end{table}

\paragraph{Fixed letter priors.}
Following \citet{position}, for each calibration item we take the geometric mean of probabilities for each displayed letter across orders and normalize across letters. The average of these vectors over calibration items gives the prior. We subtract its log from the original logits. With the same preceding-fold scheme as in Appendix~\ref{sec:signals}, Tuned answered 473 questions correctly and Base 405. Tuned gained $0.45$ pp \ci{-1.10}{2.02} relative to pooling. The corrected and pooled Tuned answers agreed on 1,444 questions. The two rules shared 95 corrections and 87 losses. Averaging the correction's gains over all five choices of single input order yielded $+0.64$ pp \ci{-0.04}{1.32} for Tuned. The intervals condition on estimated priors. All folds supply calibration items at some point. With a single fixed 99-item calibration fold and 1,901 targets, prior correction used 2,396 calls and scored 446 on the targets versus 441 for five-order pooling.

\paragraph{Two versus five orders.}
Tuned gained 28 questions from two to five orders (135 fixes, 107 losses). Base lost ten. Of the Tuned fixes, 81 came from 1,336 questions both models missed at two orders. For 1,335 such items with complete scores, the between-model gain difference was $+2.85$ pp \ci{1.42}{4.28}. Standardizing each model's strata of exact two-order top-two gaps to the smaller count in each stratum, normalized across strata, yielded $-0.31$ pp \ci{-1.98}{1.31}. The weighting can compare different items within a stratum. The margin itself can change with tuning.

\paragraph{Selective completion.}
We start with two orders and add the remaining three if generated contents disagree, or if the two-order gap ranks in the smaller half. The latter rule assigns fractional continuation weight to ties at the budget boundary. Its expected Tuned advantage over full pooling was $+0.04$ pp \ci{-0.60}{0.68}. This interval does not demonstrate equivalence. Counts of archived calls do not measure wall-clock speedups.

\section{A motivating observation on tied PMC-VQA items}
An earlier exploratory analysis selected all 12,982 questions with exactly two tied highest original scores for Tuned in a 158,783-question PMC-VQA pool. These selected items formed 12,410 original image groups. Four-order pooling went from 3,932 to 4,348 correct, or $+3.20$ pp \ci{2.15}{4.24}. The difference among 5,194 items with exactly one model correct was $1,340-1,694=-354$. On the other 7,788 items it was $1,287-517=770$. The original B/C tie configuration alone contributed 406 of the 416 additional correct answers.

Breaking the two-way ties alphabetically without pooling would have gained 588 answers. Pooling exceeded the original FP32 final projection by $0.56$ pp \ci{-0.49}{1.57}. This selected cohort motivated the unique-maximum check. Its gain cannot be extrapolated to the full pool or treated as a third independent estimate of the five-choice effect.
\clearpage
\section{When decision rules disagree on individual questions}\label{sec:worked}
Both questions in Table~\ref{tab:pairedrules} have the same original response C and the same key D. They differ in which rule restores D. The prior correction estimates a letter preference from other questions, whereas pooling compares candidate scores across presentations of the current question. We use the cross-fold prior described in Appendix~\ref{sec:alternatives}.

\begin{table}[H]
\caption{Two corrections with opposite dependencies on the decision rule. Columns 1--5 follow the orders in Figure~\ref{fig:cases}. Entries are raw Tuned logits for content D minus those for C. The final two columns report the chosen content.}
\centering\small
\begin{tabular*}{\linewidth}{@{\extracolsep{\fill}}lrrrrrrrr@{}}
\toprule
Item & 1 & 2 & 3 & 4 & 5 & Mean & Prior & Pool\\
\midrule
6221 & $-0.500$ & $+0.750$ & $+0.125$ & $+0.750$ & $-0.125$ & $+0.200$ & C & D\\
6226 & $-0.250$ & $0.000$ & $-0.125$ & $+0.375$ & $0.000$ & $0.000$ & D & C\\
\bottomrule
\end{tabular*}
\label{tab:pairedrules}
\end{table}

\paragraph{Mammographic localization (6221).}
The two original models selected different distractors, \emph{lateral} for Base and \emph{medial} for Tuned. The key was \emph{superior}. On the fourth presentation, \emph{superior} outscored \emph{medial} by 0.750 logits, yet the model selected \emph{lateral}. Across the five presentations the responses were medial, superior, oblique, lateral and lateral. The key had the highest mean score even though lateral won more presentations. The correction for letter preference retained medial.

\paragraph{Joint localization (6226).}
Base selected the keyed talonavicular joint. Tuned originally selected the tibiotalar joint. Prior correction restored the Base answer. Pooling gave the two joints exactly the same top mean logit of 22.850. The specified tie rule retained the original Tuned answer. A count of unchanged answers includes such ties as well as decisive wins.

\paragraph{How often did the methods fix the same errors?}
Across the full 2,000 questions, prior correction and pooling fixed 186 and 174 Tuned errors. They shared 95 fixes, leaving 91 unique to prior correction and 79 unique to pooling. Their 131 and 128 losses shared 87 items. The two cases in Table~\ref{tab:pairedrules} illustrate the non-overlapping corrections. They do not estimate the frequency of ties among those corrections.

\paragraph{Two ways for a gain to disappear.}
On item 6254, the aggregate returned to the original Base error. A different path appears on item 6308, where the question asks about an arrow-marked cell in a photomicrograph. Base answered E (T lymphocyte), Tuned initially selected the key C (macrophage), and pooling chose B (B lymphocytes). The five generated contents were C, D, B, B and B. The gap for B over C moved from $-0.250$ to $+0.300$ logits. Of the 106 losses among newly correct answers, 62 returned to Base and 44 moved to a third option. Forbidding a third answer would also suppress the 56 corrections obtained on other questions by that route.

\paragraph{Selection and scope.}
We chose cases after inspecting outcomes. On item 7984, contents A and E tied for the highest raw logit in the fourth order. Tuned generated the letter C, which represented content A in that order. Across all five orders, E alone had the highest mean score. On item 6240, the highest raw logits tied in orders two through four. Figure~\ref{fig:cases} reports the actual responses in each order. The examples establish neither clinical correctness nor which image features the model used.

\end{document}